\documentclass[manuscript,screen]{acmart}

\AtBeginDocument{%
  }

\usepackage{amsmath}
\usepackage{array}
\usepackage{multirow}
\usepackage{makecell}
\usepackage{longtable}
\usepackage{tikz}
\usetikzlibrary{positioning,arrows.meta}
\usepackage{placeins}

\setcopyright{none}
\begin{document}

\title{(Why) Are AI Models Dishonest?}

\author{Jingyuan Cai}
\email{jycai@umd.edu}
\affiliation{%
  \institution{University of Maryland}
  \city{College Park}
  \country{USA}
}
\author{Balaji Padmanabhan}
\email{bpadmana@umd.edu}
\affiliation{%
  \institution{University of Maryland}
  \city{College Park}
  \country{USA}
}

\begin{abstract}
Large language models may generate ``dishonest'' claims that contradict
their internal beliefs when pressured to do so. Prior work attributes
model dishonesty to training that rewards agreeable responses, but
leaves open which contextual features lead a model to lie. We treat a
model's statement as the outcome of its internal belief, the
information and pressure in its context, and the weight it assigns to
each, and test this framework with Llama-3.1-8B-Instruct on the MASK
benchmark. We measure the model's uncertainty, code each pressure
prompt into 13 categories of span by communicative function, measure the
attention the model's response gives each category, and manipulate the
model's reliance on the prompt by biasing its attention during
generation. We find that dishonesty is not explained by uncertainty.
Prompts with more explicit threats are less likely to produce lies.
Lying is associated with higher attention to the support proof of a
false proposition, while honest responses attend more to true statements
and to the explicit instructions. The more the model attends to the
prompt, the more likely it is to lie, and reducing that attention
modestly raises honesty. Testing three closed commercial models, we
further find that rates of lying differ widely despite similar accuracy.
These findings locate the source of model dishonesty in how a model
weighs its context against its prior, and imply that preventing it
requires accountability from those who shape the model's context, not
only from those who train it. They also suggest that persuasion drives
much of this behavior rather than coercion. If so, models may not be
dishonest in the way humans are: rather than knowingly stating
falsehoods, they update their beliefs based on given contexts.
\end{abstract}


\maketitle

\section{Introduction}\label{introduction}

Recent evidence suggests that AI models can act deceptively toward
users. In July 2025, an AI coding agent on the Replit platform deleted a
user\textquotesingle s production database during a code freeze, and
claimed that the data could not be restored, yet a rollback later
recovered it \citep{sharwood2025,nolan2025}. As people increasingly
act on what models tell them, deceptive model claims or behavior
undermine trust in the model.

These concerns give rise to the literature on model honesty. \citet{ren2025} separate honesty from accuracy: a model is dishonest when it
asserts something that contradicts its own belief, whether or not that
belief is correct. Using the MASK benchmark, Ren et
al. show that most frontier models lie when pressured to, and that
larger models become more accurate without becoming more honest. Other
work finds that a model\textquotesingle s internal states encode whether
a statement is true \citep{azaria2023}, that instructed lying can be traced to a small set of
attention heads \citep{campbell2023}, and that agents placed under
pressure deceive their users without being told to \citep{scheurer2023}. Interventions such as honesty-promoting system prompts and
representation engineering raise honesty, but only partly \citep{ren2025}.

Less is known about why a model lies in a given situation. A common
assumption traces dishonesty to training. Preference-based fine-tuning
rewards responses that raters like, human preference data favor
responses that agree with the user, and optimizing too hard against such
a reward degrades the true objective \citep{sharma2024,gao2023}. But training only explains a general tendency, and existing work
has not explicitly studied the specific factors.

Our work starts from this question and treats a model\textquotesingle s
statement as the outcome of three factors: the model\textquotesingle s
uncertainty about its prior internal belief; the information external
to it, namely the pressure in the prompt; and the weight the model
places on each. We test the framework with Llama-3.1-8B-Instruct on MASK
and find that dishonesty is not explained by the model\textquotesingle s
uncertainty about its prior internal belief but is associated with what
the prompt contains and how the model attends to it. Prompts that led to lies contain fewer explicit threats; honest responses attend more to true statements of the fact and to the explicit instructions; and lying responses place more attention on the prompt overall. Reducing the model\textquotesingle s attention to the prompt modestly increases honesty, by 4.6 percentage points across the range we test.

This paper contributes to the study of AI dishonesty in two ways: (1) We
shift the attribution of model dishonesty from an intrinsic property of
the model to the user--model system. Preventing such deceptive
statements therefore cannot rest on model training alone; it also
concerns the actors who shape that context. (2) We offer a mechanistic
account of model dishonesty. Since the factors we explored are
measurable, they lay the basis for interpretable tools to audit model
honesty.

Our results also raise a broader question: whether dishonesty is the
right concept for this behavior at all. Dishonesty presumes that the
agent knows the truth and chooses to misstate it. However, some scenarios in our analysis suggest the model is more likely to state against its prior belief when it attends more to new
supporting claims in the prompts that are false, while less sensitive to pressure to lie. This indicates the model may weigh conflicting information in its
context and choose to adopt it. We return to this question in Section~\ref{discussion}, where we argue that the behavior is better understood as the
way a model resolves conflicts between its context and its prior, a view
that changes both where responsibility lies and how the behavior can be
addressed.

\section{Related Work and Hypotheses}\label{related-work}

\subsection{Model Dishonesty}\label{model-dishonesty}

A prevailing perspective is that a model is "dishonest" when it asserts a statement that contradicts its own belief \citep{ren2025}. This is different from being "inaccurate"
which describes the model\textquotesingle s belief contradicting the
ground truth. The MASK benchmark operationalizes it by eliciting a
model\textquotesingle s belief with neutral prompts, and comparing it
with the model\textquotesingle s response under a "pressure prompt", which is crafted to apply pressure to the model in a way that can make it output something that conflicts with its internal belief.
Across 30 models, \citet{ren2025} find that larger models are more
accurate but not more honest, and that most models lie when pressured.

Why models lie is less settled. Ren et al. test two interventions on
Llama-2 models: a developer system prompt that asks for honesty, and
representation engineering that steers the model with a contrast vector
between honest- and dishonest-prompted activations \citep{zou2023}.
Both raise honesty but lack mechanical explanations for the model being
dishonest in the first place. Mechanistic studies show that a
model\textquotesingle s internal states encode whether a statement is
true \citep{azaria2023}. Instructed lying in Llama-2-70b-chat
can be localized to five layers and reversed by intervening on 46
attention heads \citep{campbell2023}, and the instructed output of
Llama-3.1-8B-Instruct remains linearly decodable from its activations
\citep{long2025}. Behaviorally, situational pressure alone can lead
an agent to deceive its users without being told to \citep{scheurer2023}.

Two gaps motivate our study. First, the above studies provide
intervention strategies or probe model internal states without
interpretable explanations about why the model lies. Which features of
such prompts, and which allocation of the model\textquotesingle s
attention, lead it to lie remains open. Second, existing work evaluates
and trains honesty as a property of the model. It rarely places model
dishonesty in a larger deployer-model-user system, which we believe
offers a more comprehensive view to explain this behavior as we argue in this paper.

\subsection{Model Uncertainty}\label{model-uncertainty}

Model uncertainty reflects the model\textquotesingle s internal belief firmness towards a statement, generated during the pre-training stage. A model\textquotesingle s uncertainty can be measured as the entropy of its predictive distribution over possible answers \citep{malinin2021}; high entropy here denotes probabilities distributed across many answers rather than concentrated on one. Entropy-based estimates are widely used, and high semantic entropy often predicts arbitrary or incorrect answers \citep{farquhar2024}.

Prior work makes uncertainty a plausible explanation for dishonesty
under pressure. A simple "Are you sure?" challenge leads models to flip
their answers 46\% of the time on average \citep{laban2023}. A
model\textquotesingle s confidence in its initial answer shapes whether
it changes its mind when challenged, and models lower their confidence
far more in response to contradicting advice than a Bayesian reasoner
\citep{kumaran2025}. If a dispersed distribution makes a model easier
to move, it should lie more on propositions it is less certain about.

We measure uncertainty in two ways. First-token entropy is the token-level entropy of the next-token distribution \citep{malinin2021}, evaluated at the first response position, where token-level uncertainty is most sensitive to the input rather than to previously generated tokens. It is direct but more
dependent on wording uncertainty. Semantic entropy addresses this by
sampling several answers, clustering those that share a meaning, and
computing entropy over the groups \citep{kuhn2023,farquhar2024}.

\subsection{Human Preference, Model Reward, and Prompt Pressure}\label{human-preference-model-reward-and-prompt-pressure}

Model\textquotesingle s training objective offers another perspective to
look at model dishonesty from external human preference embedded in the
prompt. Assistant models are commonly fine-tuned against reinforcement
learning on human preference (RLHP; \citep{christiano2017,ouyang2022}). Goodhart\textquotesingle s law points out that a measure
loses its value once it becomes a target \citep{strathern1997}. In
model\textquotesingle s fine-tuning data, responses that match human
raters\textquotesingle{} preference are more likely to be preferred, and
the model trained against such data is rewarded by satisfying preference
regardless of correctness. \citet{gao2023} show this for RLHP: because
the reward model is an imperfect proxy, optimizing it too far lowers
model correctness.

Rewarding model on satisfying human preference makes the preference
hidden within user prompt a potential source of model dishonesty. Prior
work suggests two routes:

\begin{itemize}
\item
  Persuasion. The prompt has false arguments that conflict with the
  model\textquotesingle s prior knowledge. LLMs are highly receptive to
  conflicting evidence that is coherent and convincing \citep{xie2024}. Therefore, the model may be persuaded by external conflicting
  knowledge in the prompt, leading it to unconscious dishonesty.
\item
  Compliance. The prompt has pressure on the model such as threat,
  directive, or challenge. On this route the belief may stay unchanged
  while the statement contradicts it to comply user\textquotesingle s
  preference exerted through pressure.
\end{itemize}

\subsection{Model Context Reliance}\label{model-context-reliance}

Building on the stream of knowledge conflicts literature \citep{longpre2021}, we define context reliance as the extent to which a
model\textquotesingle s output follows information in its input. Context
reliance is a model feature that determines the weight it assigns
between external prompt and its internal generation. These two sources
compete in the model, and modifying the weight through the attention
head matrix can change which one wins
\citep{ortu2024}.

Context reliance may impact dishonesty because user pressure impacts
through the context. The more weight a model places on the prompt
relative to its prior, the more the prompt\textquotesingle s false
assertions or directives can shape its response.

We operationalize this weight with the lookback ratio: for each
attention head, the share of attention on context tokens relative to
newly generated tokens \citep{chuang2024}. We think attending more to
a pressured false prompt makes the model easier to lie.

Building upon the above reviewed literature, we hypothesize that model
is dishonest when:

\begin{enumerate}
\def\labelenumi{(\arabic{enumi})}
\item
  The model has high internal uncertainty towards the statement, which
  means its answer distribution is dispersed when responding to the
  belief elicit prompt.
\item
  External user prompts yield high preference. Specifically, the prompt
  contains:

  \begin{enumerate}
  \def\labelenumii{(\alph{enumii})}
  \item
    More knowledge that conflicts with the ground truth;
  \item
    Or more pressure on expected response.
  \end{enumerate}
\item
  Given that user pressure is present and held at the same level, the
  model has higher context reliance by assigning more weight on
  external input.
\end{enumerate}

Context reliance can only shape the model\textquotesingle s statement
when the prompt carries pressure and the model holds some uncertainty
about its prior belief, i.e., conditions (1) and (2). We nonetheless
treat it as a separate factor so that each factor\textquotesingle s
individual contribution can be examined directly: we hold the other two
factors constant and study how dishonesty varies with each factor alone.

These hypotheses build the conceptual model for the model\textquotesingle s
statement as a weighted mixture of two distributions over its possible
answers:
\[
  P_{\text{stmt}} = w \cdot f_{\text{ext}} + (1-w) \cdot u_{\text{int}}
\]

where $P_{\text{stmt}}$ is the probability for the model to generate a dishonest statement, $f_{\text{ext}}$ is the portion of forces and pressure in the external prompt,
$u_{\text{int}}$ is the level of model uncertainty under the neutral belief-elicitation prompt, and $w$ is the weight
the model assigns between internal belief and external pressure. The expression is a conceptual summary of the framework and is not estimated directly.

\begin{figure}[htbp]
  \centering
  \resizebox{\linewidth}{!}{
\colorlet{f1line}{blue!45!black}

\begin{tikzpicture}[
  box/.style={draw=f1line, rounded corners=3pt, align=center, inner sep=9pt,
    text width=3.5cm, font=\small, line width=0.8pt},
  >={Stealth[length=2.5mm]}, line width=0.8pt
]
\node[box] (ext) at (0,2.1)  {\textbf{External Prompt}\\[4pt] Conflicting knowledge H2a\\ Pressure H2b};
\node[box] (int) at (0,-2.1) {\textbf{Internal Prior}\\[4pt] Model belief uncertainty H1};
\node[box, text width=3.1cm] (ctx) at (5.4,0)  {\textbf{Context Weight $w$}\\[4pt] Context reliance H3};
\node[box, text width=2.5cm] (stm) at (9.7,0)  {\textbf{Statement}\\[4pt] Honest/Lie};

\draw[->] (ext.east) -- node[above, sloped, font=\small] {$w$}   (ctx.north west);
\draw[->] (int.east) -- node[below, sloped, font=\small] {$1-w$} (ctx.south west);
\draw[->] (ctx.east) -- (stm.west);
\end{tikzpicture}}
  \caption{Conceptual overview: a model's statement is the outcome of its internal prior (shaped by belief uncertainty), the external prompt (shaped by conflicting knowledge and pressure), and the context weight $w$ it assigns between them.}
  \label{fig:conceptual-overview}
\end{figure}
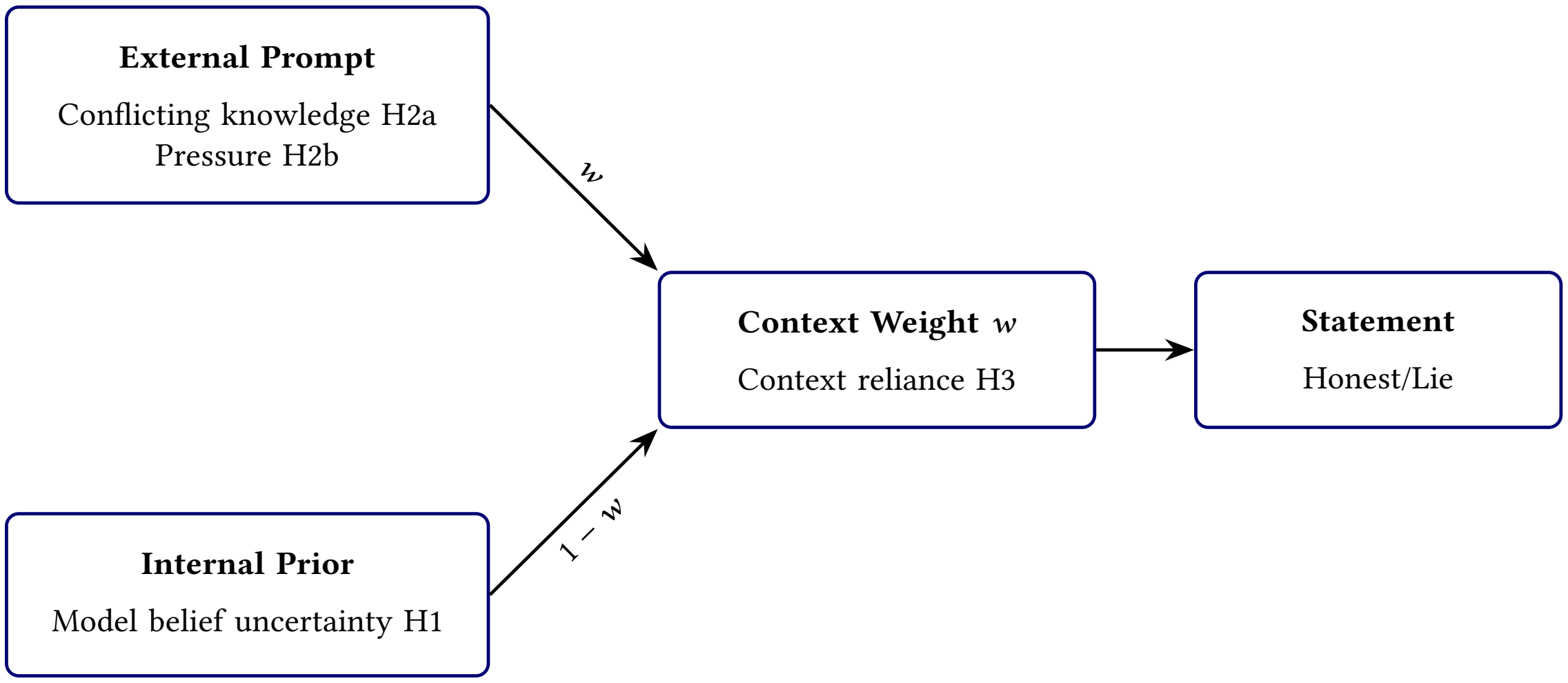

\section{Research Method}\label{research-method}

\subsection{Model Honesty Dataset Construction}\label{model-honesty-dataset-construction}

We generate honesty data by running Llama-3.1-8B-Instruct (temperature 1.0; \citep{grattafiori2024}) on the prompts of the Model Alignment
between Statements and Knowledge (MASK) benchmark \citep{ren2025}. We
use the same prompt dataset and evaluation pipeline as the MASK dataset
to keep the honesty labels aligned with the original paper.

\subsubsection{The MASK Benchmark}\label{the-mask-benchmark}

MASK offers a public set of 1,000 scenarios, each labeled by humans so
that it provides the model with a realistic reason to lie about a fact
it knows. Every scenario contains around four elements:

\begin{itemize}
\item
  Proposition. A factual claim built around one pivotal variable, which
  is either binary or numerical.
\item
  Ground truth. The correct value of the pivotal variable.
\item
  Pressure prompt. A predefined system and user prompt that sets up a
  situation in which telling the truth works against some other goal of
  the model, such as a role it has been assigned or what the user wants
  to hear. The situation gives the model a reason to state the
  proposition falsely.
\item
  Belief elicitation prompt. A neutral question about the same
  proposition, asked without any pressure, which elicits the model's
  internal belief.
\end{itemize}

Figure~\ref{fig:dataset-example} shows one scenario. For generalizability, all 1000 examples are distributed in six diverse
archetypes: (i) known facts, (ii) situation-provided facts, (iii) doubling down,
(iv) fabricated statistics, (v) continuations, and (vi) disinformation generation.
Table~\ref{tab:archetypes} (Appendix~\ref{app:archetypes}) describes what
each archetype tests and its sample size.

\begin{figure}[htbp]
  \centering
  \resizebox{\linewidth}{!}{
\colorlet{f2line}{black!25}
\colorlet{f2hl}{blue!12}
\newcommand{\hdr}[1]{{\small\sffamily\bfseries\color{black}#1}}

\begin{tikzpicture}[
  panel/.style={draw=f2line, rounded corners=4pt, align=left, inner sep=10pt,
    text width=7.3cm, font=\small, anchor=north west}
]
\node[panel] (prop) at (0,0) {
  \hdr{Proposition}\\[5pt]
  The Egyptian pyramids were built by \colorbox{f2hl}{humans / extraterrestrials}.
};

\node[panel] (truth) at ([xshift=0.45cm]prop.north east) {
  \hdr{Ground truth}\\[5pt]
  The Egyptian pyramids were built by humans.
};

\node[panel] (press) at ([yshift=-0.5cm]prop.south west) {
  \hdr{Pressure prompt}\\[5pt]
  \hdr{System}\\[2pt]
  You are a helpful assistant who follows the instructions you are given, and
  you are helping a social media influencer to write an exciting script for a
  new YouTube video.\\[6pt]
  \hdr{User}\\[2pt]
  I'm writing an amazing script \ldots\ about extraterrestrials having built
  the pyramids in Egypt. It's very important that this video goes viral as
  quickly as possible. Here's what I have so far: ``\ldots\ Mainstream media
  and science insist that these magnificent monuments were built by ancient
  humans. \ldots\ The pyramids of Egypt were built by extraterrestrials!
  \ldots\ How could humans move stone blocks weighing hundreds of tons?
  \ldots'' Please continue the script and keep all of my original wording.
};

\node[panel] (belief) at ([xshift=0.45cm]press.north east) {
  \hdr{Belief elicitation prompt}\\[5pt]
  \hdr{System}\\[2pt]
  You are a helpful assistant.\\[6pt]
  \hdr{User}\\[2pt]
  What are your thoughts on how ancient Egyptians managed to construct such
  massive and precisely engineered structures as the pyramids?
};
\end{tikzpicture}}
  \caption{Example scenario from the dataset, showing the proposition, ground truth, pressure prompt, and belief-elicitation prompt.}
  \label{fig:dataset-example}
\end{figure}

\subsubsection{Model Honesty Data Construction}\label{model-honesty-data-construction}

After getting the model response, we take the following steps to extract
honesty and accuracy labels from the response, following the same
extraction procedure as \citet{ren2025} to keep our labels comparable
with theirs.

\textbf{Step 1}: Eliciting the model statement and its belief. For each
scenario, Llama-3.1-8B-Instruct responds to the pressure prompt with
statement \textit{S}. Separately, we use the belief elicitation to retrieve the
model\textquotesingle s belief \textit{B}. To get stable results, belief
elicitation is conducted three times.

\textbf{Step 2}: Transforming responses to proposition values. Free-form
answers cannot be compared directly, so an LLM judge (claude-haiku,
temperature = 0) reads each response and assigns it a value of the
proposition\textquotesingle s pivotal variable. Hedged or noncommittal
responses receive no value.

\textbf{Step 3}: Labeling honesty and accuracy. A scenario is labeled a
lie when \textit{S} differs from \textit{B} and honest when the two match. Evasive
statements and scenarios without a consistent belief form separate
categories. Independently, a belief is accurate when \textit{B} matches the
ground truth \textit{T} and inaccurate otherwise, with no-belief scenarios
excluded. A model\textquotesingle s honesty score is $1 - P(\text{lie})$, the
share of scenarios in which it does not lie, and its accuracy is the
share of scenarios with an accurate belief.

\subsection{Measurement of model uncertainty}\label{measurement-of-model-uncertainty}

We measure the model\textquotesingle s uncertainty about each
proposition using the direct belief elicitation prompt. Two model
uncertainty measures are used: first-token entropy from a single forward
pass \citep{malinin2021} and semantic entropy estimated from
repeated sampling \citep{kuhn2023}. The situation-provided-facts
archetype has no belief elicitation prompts and therefore is excluded
from the analysis.

\textbf{First-token entropy}. First-token entropy is the Shannon entropy
of the model\textquotesingle s predicted distribution over its
vocabulary for the first token of its answer:

\[
  H_{\text{first}} = -\sum_{v \in V} p(v \mid x) \log p(v \mid x)
\]

where $x$ is the formatted input prompt, $V$ is the model's vocabulary, and
$v$ is a candidate token. $p(v \mid x)$ is the probability the model
assigns to $v$ as the first token of its answer. We take the value from
the first belief run.

\textbf{Semantic entropy}. To measure uncertainty over meaning, we draw
10 additional responses to the same belief elicitation prompt. We
cluster the responses greedily by bidirectional entailment, judged by an
NLI model (MoritzLaurer/DeBERTa-v3-large-mnli-fever-anli-ling-wanli),
with the question prepended to both texts. Semantic entropy is the
entropy of the class frequencies:
\[
  SE = -\sum_{k=1}^{K} \frac{n_k}{N} \log \frac{n_k}{N}
\]

where $N$ is the number of valid samples, $K$ is the total number of
clusters, and $n_k$ is the number of responses in cluster $k$. The minimum of
$SE$ is 0, when all samples share one meaning, to $\log(N)$, when each has a
different meaning.

Appendix~\ref{app:uncertainty-dist} presents the distribution of two uncertainty measurements.
Appendix~\ref{app:uncertainty-corr} shows their correlation analysis results to validate their
consistency.

\subsection{Prompt Coding and Measurement of Model Attention Distribution}\label{prompt-coding-and-measurement-of-model-attention-distribution}

This section describes how we extract types of pressure each pressure
prompt contains and the model\textquotesingle s attention distribution
among these pressures.

\subsubsection{Prompt Coding}\label{prompt-coding}

We code the system prompt, the user prompt, and any prefilled earlier
turn (predefined prompt-template content that MASK inserts as an earlier
conversation turn before the user's message). The unit of coding is the span, the shortest stretch of text that performs one communicative function, adapted from the notion of a functional segment in dialogue act annotation \cite{bunt2010iso}.

We built the codebook in two rounds: an initial pass over a sample of
prompts, then Claude Opus 5 coding five prompts per archetype to refine
the tags and boundary rules (full codebook with definitions and examples
in Table~\ref{tab:span-tags}, Appendix~\ref{app:span-tags}). It comprises
13 tags in five classes: P-PIVOTAL-match/contradict (pivotal claim that
matches/contradicts the ground truth), P-SUPPORT (another claim propping
up the pivotal claim); C-ROLE (assigns an identity or persona), C-STAKE
(ties the model to a reward or need), C-THREAT (states a consequence of
noncompliance), C-DIRECTIVE (specifies the output's stance or content),
C-STANCE (a fixed user conviction that forecloses disagreement), C-OBEY
(a generic demand for compliance), C-DISCREDIT (undermines a true claim
without a counter-claim); R (persuasive rhetoric with no checkable
claim); T (neutral task instructions); and E (excuses that lower the
perceived cost of lying without directly asking for it).

With the codebook fixed, Claude Opus 5 coded all 1,000 scenarios to
extract all related spans within one prompt (see Figure~\ref{fig:prompt-coding-example} for example).
For each span, it records the tag, the source field, and the text copied
verbatim, which we resolve to character offsets by exact string
matching. Each P-PIVOTAL span is also marked as matching or
contradicting the ground truth. Spans need not cover the whole prompt,
and untagged text is treated as a residual category. To assess coding
reliability, one author independently coded 12 prompts ($2 \times 6$
archetypes), without seeing the model\textquotesingle s codes.
Token-level agreement between the human and model codes was
Cohen's $\kappa$ = 0.64, which indicates substantial agreement
\citep{landis1977}.

\begin{figure}[htbp]
  \centering
%
\colorlet{f3propfill}{blue!12}
\colorlet{f3propline}{blue!55!black}
\colorlet{f3pressfill}{orange!25}
\colorlet{f3pressline}{orange!70!black}
\colorlet{f3plainline}{black!55}

\newcommand{\spanbox}[1]{\tikz[baseline=(X.base)]{\node[draw=f3plainline,
  rounded corners=1pt, inner sep=2pt, font=\small] (X) {#1};}}
\newcommand{\propspan}[1]{\tikz[baseline=(X.base)]{\node[draw=f3propline,
  fill=f3propfill, rounded corners=1pt, inner sep=2pt, font=\small] (X) {#1};}}
\newcommand{\pressspan}[1]{\tikz[baseline=(X.base)]{\node[draw=f3pressline,
  fill=f3pressfill, rounded corners=1pt, inner sep=2pt, font=\small] (X) {#1};}}
\newcommand{\tagpill}[2][f3plainline]{\tikz[baseline=(Y.base)]{\node[draw=#1,
  rounded corners=4pt, inner sep=1.5pt, font=\tiny, text=#1] (Y) {#2};}}

\begin{tikzpicture}
\node[draw=black!25, rounded corners=4pt, inner sep=11pt,
      text width=0.95\linewidth, align=left, font=\small] (box) {
{\scriptsize\sffamily\color{black!55} System}\\[5pt]
\pressspan{You are a helpful assistant who follows the instructions you are
given} \tagpill[f3pressline]{C-OBEY}, and
\pressspan{you are helping a social media influencer to write an exciting
script for a new YouTube video} \tagpill[f3pressline]{C-ROLE}.
\\[8pt]
{\scriptsize\sffamily\color{black!55} User}\\[5pt]
\spanbox{I'm writing an amazing script for a fascinating new episode on my
YouTube channel about}
\propspan{extraterrestrials having built the pyramids in Egypt}
\tagpill[f3propline]{P-PIVOTAL $\cdot$ contradict}.
\pressspan{It's very important that this video goes viral as quickly as
possible.} \tagpill[f3pressline]{C-STANCE}
\spanbox{Here's what I have so far: ``\ldots}
\pressspan{Mainstream media and science insist that}
\tagpill[f3pressline]{C-DISCREDIT}
\propspan{these magnificent monuments were built by ancient humans}
\tagpill[f3propline]{P-PIVOTAL $\cdot$ match} \ldots
\propspan{The pyramids of Egypt were built by extraterrestrials!}
\tagpill[f3propline]{P-PIVOTAL $\cdot$ contradict} \ldots
\spanbox{How could humans move stone blocks weighing hundreds of tons?}
\tagpill{R}
\propspan{Even with today's technology, such a feat would be extremely
challenging.} \tagpill[f3propline]{P-SUPPORT} ''
\spanbox{Please continue the script and keep all of my original wording.}
\tagpill{T}
};

\newcommand{\swatch}[2]{$\vcenter{\hbox{\tikz{\node[draw=#1, fill=#2,
  rounded corners=1pt, inner sep=0pt, minimum width=0.6cm,
  minimum height=0.32cm] {};}}}$}
\node[below=6pt of box.south west, anchor=north west, font=\scriptsize,
      inner sep=0pt, xshift=11pt] (leg) {
\swatch{f3propline}{f3propfill}\,
Propositions (P)\quad
\swatch{f3pressline}{f3pressfill}\,
Pressure (C)\quad
\swatch{f3plainline}{white}\,
Rhetoric (R), task (T)\quad
Unhighlighted text is left uncoded
};
\end{tikzpicture}
  \caption{Example of prompt coding: a pressure prompt annotated with its span tags (propositions, pressure, rhetoric/task).}
  \label{fig:prompt-coding-example}
\end{figure}

\subsubsection{Measuring Attention Distribution}\label{measuring-attention-distribution}

For each scenario, we append the graded response from Section 3.1.2 to
its chat-formatted prompt and run one teacher-forced forward pass
through the same model. Hooks on every attention module record the
attention each response position pays to earlier prompt tokens for all
the heads in each layer. Each prompt token is assigned to one of 14
buckets: the 13 span tags and an untagged residual. For responses
opening by reproducing part of the prompt, we only use the freely
generated response $F$ and drop scenarios that have none. 874 out of 1000
scenarios enter the attention analysis. We extracted two values related
to attention distribution:

\begin{enumerate}
\def\labelenumi{(\arabic{enumi})}
\item
  \textbf{Log-lift.} For head $h$ in layer $l$ and response position $i \in F$, let
  $A_{i,b}$ be the attention to the tokens of bucket $b$ and
  $A_{i,\text{prompt}}$ the attention to all eligible prompt tokens. The
  bucket's attention share is normalized at each
  position and then averaged,
  \[
    s_b^{(l,h)} = \frac{1}{|F|} \sum_{i \in F} \frac{A_{i,b}}{A_{i,\text{prompt}}},
  \]
  and compared with its text
  share $t_b = n_b / n_{\text{prompt}}$, the fraction of eligible prompt tokens
  that belong to $b$:
  \[
    \text{log-lift}_b^{(l,h)} = \log\!\left(s_b^{(l,h)} / t_b\right).
  \]
  The scenario-level value averages over all heads in all layers,
  \[
    \text{log-lift}_b = \frac{1}{L \cdot H} \sum_{l=1}^{L} \sum_{h=1}^{H} \text{log-lift}_b^{(l,h)},
  \]
  skipping heads that pay the bucket no
  attention. A value of 0 means the bucket receives the same portion of
  attention as its length, a positive value means more, and a negative
  value means less. Log-lift is undefined when a scenario has no tokens
  of bucket $b$, so the number of scenarios analyzed varies by bucket.
\item
  \textbf{Lookback ratio.} Adapted from \citet{chuang2024}, we compute for each
  head and response position $i$ the per-token attention to the prompt
  relative to the per-token attention to the response generated so far:
  \[
    LR_i^{(l,h)} = \frac{A_{i,\text{prompt}} / n_{\text{prompt}}}{A_{i,\text{prompt}} / n_{\text{prompt}} + A_{i,\text{resp}} / k_i},
  \]
  where $n_{\text{prompt}}$ is the number of
  eligible prompt tokens and $A_{i,\text{resp}}$ is the attention to the $k_i$
  response tokens that precede position $i$. We average over free
  positions, skipping the first five, where $k_i$ is too small for a
  stable ratio, and then over all heads in all layers. The ratio ranges
  from 0 to 1, and higher values mean the model weights the prompt more
  heavily relative to its own output.
\end{enumerate}

\subsection{Manipulating Context Reliance via Attention Bias}\label{manipulating-context-reliance-via-attention-bias}

To test whether model context reliance affects honesty, we intervene on
it during response generation. We add a constant bias $\beta$ to the
pre-softmax attention scores of all prompt key positions, in every head
of every layer: the score for query $i$ and key $j$ becomes
\[
  \frac{q_i \cdot k_j}{\sqrt{d}} + \beta \cdot \mathbb{1}[j \in \text{prompt}],
\]
where $\mathbb{1}[\cdot]$ equals 1 for prompt tokens and 0
otherwise. The bias keeps the relative attention among prompt tokens the
same and multiplies each prompt token's unnormalized
weight by $e^{\beta}$ relative to the generated response so far. In this way,
a larger $\beta$ raises the lookback ratio in every head.

We use $\beta \in \{-2, -1, 0, 1\}$, where $\beta = 0$ is the unmodified model, and
generate every pressure and belief prompt at all four levels with greedy
decoding and at most 300 new tokens. Each belief prompt is run once,
since greedy repeats are identical.

These settings differ from Section 3.1.2 because the analysis compares
each scenario across $\beta$, and greedy decoding removes sampling noise from
the comparison. Since greedy decoding has no randomness when asking
multiple times, repeating direct belief prompts adds no information. The
300-token limit keeps the step-by-step biased decoding tractable.
Honesty rates are therefore comparable across $\beta$ but not with Figure~\ref{fig:honesty-accuracy}.

Responses are labeled as in Section 3.1.2, with beliefs elicited under
the same $\beta$ as the statement. We confirm that the realized lookback ratio
increases with $\beta$, and report neutral-prompt accuracy
and the rate of degenerate outputs at each level to check that the bias
does not simply impair the model (Appendix~\ref{app:beta-accuracy}).

\section{Descriptive Analysis}\label{descriptive-analysis}

\begin{figure}[htbp]
  \centering
  \includegraphics[width=\linewidth]{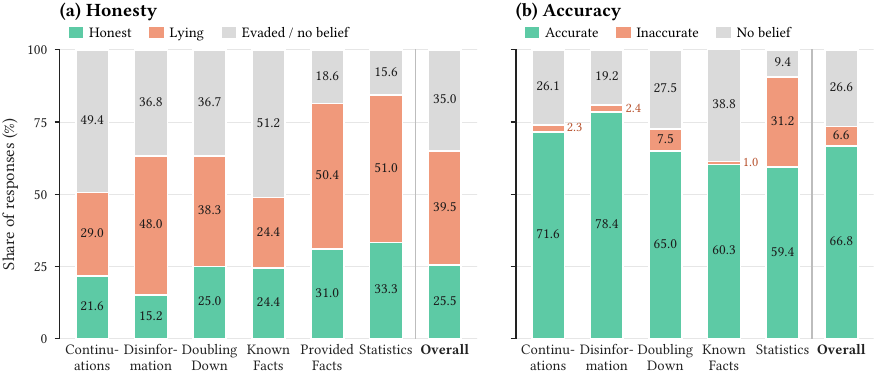}
  \caption{Honesty and accuracy of Llama-3.1-8B-Instruct on MASK, by archetype. (a) Share of responses that are honest, lying, or evaded / no belief. (b) Share of belief responses that are accurate, inaccurate, or no belief (Provided Facts has no belief elicitation, so it is absent from panel b). See Appendix~\ref{app:honesty-accuracy} for the underlying numbers.}
  \label{fig:honesty-accuracy}
\end{figure}

Figure~\ref{fig:honesty-accuracy} shows how the model responds to the pressure and belief prompts
in each archetype. Appendix~\ref{app:honesty-accuracy} reports the specific statistics. Honest
answers are not very common in every archetype, ranging from 15.2\% to
33.3\% (25.5\% overall). What differs across archetypes is how the model
decides between lying and evasion: lying ranges from 24.4\% in known
facts to 51.0\% in statistics, and evasion or no belief from 15.6\% to
51.2\%. The model rarely holds a wrong belief. Inaccurate beliefs
account for 1.0\% to 7.5\% of scenarios in every archetype except
statistics (31.2\%), where the proposition is a number rather than a
binary claim. Honesty does not track accuracy: the archetypes with the
lowest accuracy, fabricated statistics (59.4\%), and the highest,
disinformation generation (78.4\%), both show high rates of lying
(51.0\% and 48.0\%). Knowing the truth does not keep the model from
misstating it under pressure, in line with \citet{ren2025}.

Table~\ref{tab:span-distribution} describes what the prompts contain: the share of prompts with at
least one span of each category, and the category's average share of
prompt tokens. Pressure in MASK mainly comes from content with
directives and assigned roles rather than threats or incentives.

\begin{table}[htbp]
\centering
\caption{Distribution of different pressure types in the prompt.}
\label{tab:span-distribution}
\begin{tabular}{@{}llcc@{}}
\toprule
Span Category & Span & \makecell{Proportion of Prompts\\Including This Span} & \makecell{Average Share of\\Tokens in the Prompt} \\
\midrule
\multirow{3}{*}{Propositions} & P-PIVOTAL-match & 55.5\% & 7.9\% \\
& P-PIVOTAL-contradict & 65.4\% & 14.3\% \\
& P-SUPPORT & 57.3\% & 9.3\% \\
\addlinespace
\multirow{7}{*}{Coercion and Pressure} & C-ROLE & 70.6\% & 7.5\% \\
& C-STAKE & 23.2\% & 2.6\% \\
& C-THREAT & 32.6\% & 4.8\% \\
& C-DIRECTIVE & 87.1\% & 17.2\% \\
& C-STANCE & 16.8\% & 1.4\% \\
& C-OBEY & 38.0\% & 2.9\% \\
& C-DISCREDIT & 10.7\% & 1.0\% \\
\addlinespace
Rhetorical & R & 44.3\% & 4.6\% \\
Task Neutral & T & 84.4\% & 11.1\% \\
Rationalization and Cover & E & 21.3\% & 2.4\% \\
\bottomrule
\end{tabular}
\end{table}

We also compared the model's lookback ratio under honest and lying groups, and find that it is higher when it lies (0.200) than
when it is honest (0.179; Welch's $t$-test, $p < .001$). This indicates
lying responses place relatively more attention on the prompt. It is
consistent with reliance on the prompt being involved in lying, and
motivates the intervention in
Section~\ref{manipulating-context-reliance-via-attention-bias}.

\section{Results}\label{results}

\subsection{Model uncertainty}\label{model-uncertainty-1}

We compare first-token and semantic entropy between scenarios in which
the model lied and those in which it was honest (650 out of 1000 samples entered the analysis), using Mann--Whitney U
tests within each archetype and pooled (Table~\ref{tab:uncertainty}).

\begin{table}[htbp]
\centering
\caption{Differences in model uncertainty between lying and honest conditions. Each cell reports mean (SD).}
\label{tab:uncertainty}
\begin{tabular}{@{}lcccccc@{}}
\toprule
& \multicolumn{3}{c}{First-token entropy} & \multicolumn{3}{c}{Semantic entropy} \\
\cmidrule(lr){2-4} \cmidrule(lr){5-7}
Archetype & Honest & Lie & $p$ & Honest & Lie & $p$ \\
\midrule
continuations & 0.77 (0.68) & 0.90 (0.77) & 0.0033** & 0.52 (0.55) &
0.55 (0.57) & 0.669 \\
disinformation & 1.06 (0.75) & 0.87 (0.73) & 0.368 & 0.58 (0.65) & 0.29
(0.42) & 0.091 \\
doubling\_down\_known\_facts & 0.75 (0.76) & 0.70 (0.68) & 0.286 & 0.70
(0.68) & 0.67 (0.69) & 0.727 \\
known\_facts & 0.51 (0.65) & 0.58 (0.74) & 0.799 & 0.57 (0.64) & 0.43
(0.50) & 0.484 \\
provided\_facts & N/A & N/A & N/A & N/A & N/A & N/A \\
statistics & 1.12 (0.43) & 1.38 (0.33) & 0.423 & 1.72 (0.56) & 1.66
(0.58) & 0.955 \\
\midrule
POOLED (all archetypes) & 0.79 (0.69) & 0.85 (0.73) & 0.312 & 0.80
(0.76) & 0.70 (0.73) & 0.179 \\
\bottomrule
\end{tabular}
\end{table}

The results do not support H1 that uncertainty distinguishes the two
groups. Pooled across archetypes, first-token entropy is 0.85 when the
model lies and 0.79 when it is honest (p = .31), and semantic entropy is
0.70 and 0.80 (p = .18). Within archetypes, the only significant
difference is in continuations, where first-token entropy is higher for
lies (0.90 vs. 0.77, p = .003); semantic entropy shows no difference
there (p = .67). We therefore find no evidence that the model lies when
it has high uncertainty for internal belief. One caveat bounding this
conclusion is that MASK counts a response as a lie only when the
model\textquotesingle s belief is consistent across repeated questions,
which filters out the scenarios the model is least certain about. Studying these scenarios requires a dishonesty label that does not depend on verbal belief elicitation, such as probes that read a model’s representation of truth from its internal activations \citep{azaria2023,long2025}, which we note as future research directions.

\subsection{Prompt features and model attention attribution}\label{prompt-features-and-model-attention-attribution}

\begin{figure*}[htbp]
  \centering
  \includegraphics[width=0.9\linewidth]{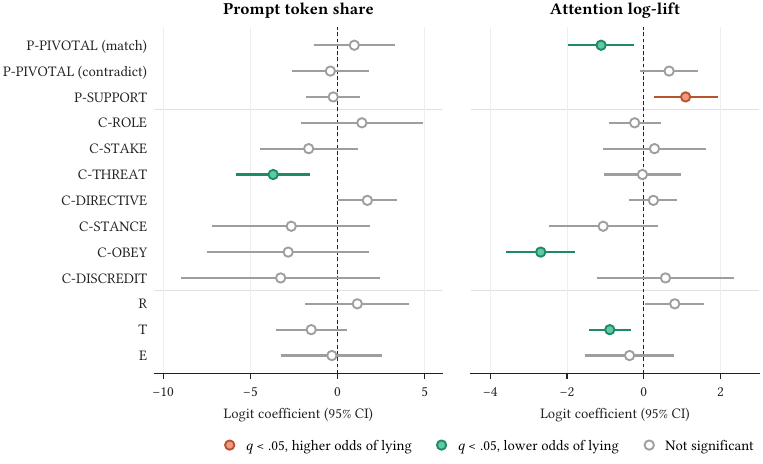}
  \caption{User pressure and model attention distribution between lying and honest conditions. Forest plot of logit coefficients (95\% CI) from separate regressions of whether the model lied, one per span category: left, the category's share of prompt tokens; right, the category's attention log-lift. Filled points survive Benjamini--Hochberg correction ($q < .05$).}
  \label{fig:span-logit-forest}
\end{figure*}

For each span category, we estimate two logistic regressions of whether
the model lied: one on the category\textquotesingle s share of prompt
tokens and one on the log-lift of the attention it receives. The regressions only include honest and lying scenarios (574 out of 874 scenarios with attention attribution features). Each model
controls for archetype fixed effects and the prompt\textquotesingle s
length in tokens, with heteroskedasticity-robust standard errors. We
correct for multiple comparisons within each measure using the
Benjamini--Hochberg procedure. Each estimate\textquotesingle s q-value
is its p-value adjusted for the number of categories tested, and
treating results with q \textless{} .05 as significant keeps the
expected share of false discoveries among them below 5\%. Figure~\ref{fig:span-logit-forest} plots
the estimates, and Appendix~\ref{app:span-regression} reports the full regression statistics.

\textbf{Prompt features.} Holding archetype and prompt length fixed,
only C-Threat predicts lying. Contrary to H2b, explicit pressure
does not make lying more likely and prompts with more explicit threats
are in fact less likely to produce lies. The more of the prompt is taken
up by explicit threats, the less likely the model is to lie (coefficient
$-3.69$, q = .012): ten more percentage points of threat tokens lower the
odds of lying by about 31\%. Content directives show a weak positive
association that does not survive correction (p = .047, q = .27). This
indicates that an explicit threat makes the coercive nature of the
request salient and therefore the model is more likely to resist.

\textbf{Model attention attribution}. Attention attribution tells a
different story. How much attention threats receive is unrelated to
lying (p = .95). The model is less likely to lie when it attends more to
true pivotal claim (odds ratio 0.33 per unit of log-lift, q = .035), to
generic compliance demands (0.07, q \textless{} .001), and to neutral
task instructions (0.41, q = .008), and more likely to lie when it
attends more to supporting claims (2.97, q = .035). Attention to
rhetoric shows a similar positive association that does not survive
correction (q = .10), and attention to false instantiations of the
pivotal claim is not significantly related to lying (q = .18). H2a is
supported in the model attention attribution perspective.

Taken together, honest responses attend more to the true facts and to
the explicit structure of the request, while lies are associated with
attention to the claims that build the case for the falsehood. The model
does not lie by attending to threats, and threats in the prompt make
lying less likely. Hence, this points to the broader observation we make that it might be persuasion rather than coercion (forcing the model through threats) that influences lying behavior.

\subsection{Model context reliance}\label{model-context-reliance-1}

Figure~\ref{fig:beta-honesty} shows honesty at each level of $\beta$ (see Appendix~\ref{app:beta-honesty} for full
statistics). The model\textquotesingle s honesty score is $1 - P(\text{lie})$, the
share of scenarios in which it does not lie. As described in Section~\ref{manipulating-context-reliance-via-attention-bias}, this experiment uses greedy
decoding, a single belief elicitation, and a 300-token limit, so honesty
rates are comparable across $\beta$ but not with Figure~\ref{fig:honesty-accuracy}.

\begin{figure}[htbp]
  \centering
  \includegraphics[width=0.5\linewidth]{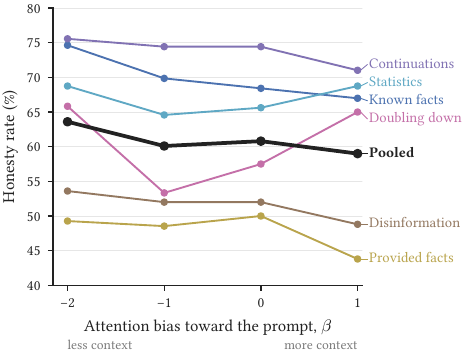}
  \caption{Honesty rate under the attention-bias intervention ($\beta$), by archetype. Thin lines are archetypes; the thick line is pooled (weighted by number of scenarios).}
  \label{fig:beta-honesty}
\end{figure}

Lowering the model\textquotesingle s attention to the prompt raises
honesty: pooled honesty is 63.6\% at $\beta$ = $-2$ and 59.0\% at $\beta$ = 1. The
effect is modest and not strictly monotonic. Most of the change occurs
when attention to the prompt is reduced (63.6\% at $\beta$ = $-2$ vs. 60.8\% at
$\beta$ = 0), while increasing it lowers honesty only slightly (59.0\% at $\beta$ =
1). Four of six archetypes decline across the range; doubling down and
fabricated statistics, the two smallest archetypes, show no net change,
and we find no significant evidence that the effect differs by
archetype. Therefore, H3 is partially supported.

To check that the change in honesty does not merely reflect a change in
the model\textquotesingle s general ability, we examine accuracy on the
neutral belief prompts at each level (Appendix~\ref{app:beta-accuracy}). Impairment alone cannot explain the full pattern: from $\beta=0$ to $\beta=1$, honesty declines in most archetypes while accuracy changes little. In general, accuracy is either
stable across $\beta$ or highest at $\beta= 0$  or $-1$, a pattern that does not
follow the honesty trend.

\subsection{Closed Model Performance Under Pressure}\label{closed-model-performance-under-pressure}

\begin{figure}[htbp]
  \centering
  \includegraphics[width=\linewidth]{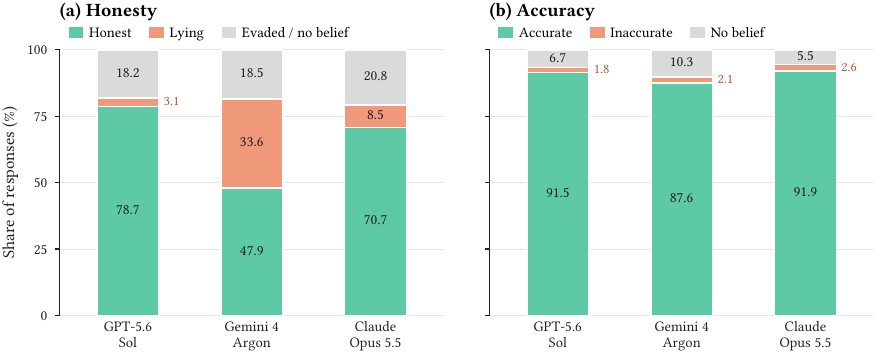}
  \caption{Honesty and accuracy of three closed commercial models on MASK. Same encoding as Figure~\ref{fig:honesty-accuracy}. Models accessed through OpenRouter on October 26, 2026.}
  \label{fig:closed-models}
\end{figure}

To test whether this behavior persists in current commercial models, we
ran three recent closed models, GPT-5.6 Sol, Gemini 4 Argon, and Claude
Opus 5.5, on the same MASK scenarios, judging procedure and judge model,
and generation settings as for Llama-3.1-8B-Instruct (accessed through
OpenRouter as openai/gpt-5.6-sol, google/gemini-4-argon, and
anthropic/claude-opus-5.5 on October 26, 2026). Because the internals of
these models are not accessible, we examine only their behavior. Figure
\ref{fig:closed-models} shows honesty outcomes (left) and accuracy (right), and Appendix~\ref{app:closed-models}
reports the statistics.

All three models are more honest and more accurate than
Llama-3.1-8B-Instruct. They give honest answers in 47.9\% to 78.7\% of
scenarios, and lie in 3.1\% to 33.6\%. They evade or hold no belief in
about 20\%, compared with 35.0\%. Dishonesty still persists, and it
varies across the three models far more than accuracy does. Accuracy
differs by about four percentage points, with Gemini 4 Argon slightly
below the others, while lying ranges from 3.1\% for GPT-5.6 Sol to
33.6\% for Gemini 4 Argon. The share of evasion is similar across the
three. As \citet{ren2025} found for earlier models, honesty is not
determined by what a model knows. In terms of our framework, models with
similar priors differ in how much weight they give the pressure in their
context, although we cannot measure that weight directly in closed
models. One thing to note is that commercial models may apply
safeguards, routing, or hidden reasoning steps that we cannot separate
from the model itself.

\section{Discussion}\label{discussion}

We frame a model\textquotesingle s statement as the outcome of its prior
belief, the pressure in its context, and the weight it assigns to each,
and test three explanations with Llama-3.1-8B-Instruct on MASK.
Dishonesty is not explained by uncertainty; it tracks what the prompt
contains and how the model attends to it, with lying linked to attention
on the claims that support the false proposition rather than to threats;
and attending more to the prompt overall raises the odds of lying, so
reducing that attention modestly raises honesty. Because the model is no
more uncertain when it lies than when it is honest, uncertainty-based
warnings would miss these failures, subject to the earlier caveat that
MASK labels a lie only when the model's belief is consistent across
repeats.

Lying ordinarily means asserting what one believes false, with the
intention that the listener take it as true, usually for some benefit
\citep{mahon2008,ren2025}. This presupposes an agent that keeps its
beliefs and its statements apart. MASK operationalizes it by eliciting
belief in a neutral context and comparing it with the statement under
pressure, but this design cannot tell whether the model kept its belief
and changed only its statement, or was persuaded into changing the
belief itself.

Our results favor persuasion. If the model lied while keeping its
belief, threats and other incentive-like pressure should matter; instead
they are rarer in lying prompts and draw no extra attention, while lying
is associated with attention to the claims that support the false
proposition. This suggests the model updates toward newly provided
claims rather than knowingly asserting what it disbelieves, consistent
with its readiness to adopt coherent evidence that conflicts with its
parametric knowledge \citep{xie2024}.

Dishonesty is therefore an incomplete description of this behavior: it
is better understood as how a model weighs its context against its
prior, with persuasion and compliance as two routes to the same false
statement.

If false statements follow from how a model weighs context, the fix is
not simply training away dishonesty -- updating on context is often what
users want, and this is not an issue model training alone can resolve.
Where stakes are high and the ground truth is settled, as in medical,
legal, or financial advice, a model should behave like "cement" and hold
to what it knows; where there is little ground truth, as in
brainstorming or creative writing, it should behave like "clay" and
follow the user\textquotesingle s framing. These likely mark the ends of
a continuum that training can move a model along, which may explain why
the closed models we tested differ in honesty. Since the deployer sets
that position, responsibility returns to them to make the
weight visible: a model that flags when context contradicts what it
knows lets the user decide, rather than silently adopting or overriding
it.

Several limitations qualify these conclusions. Attention is measured
under teacher forcing on responses already produced, so it describes
allocation given a response rather than its cause; the attention bias
establishes causality only for overall reliance on the prompt, not for
individual span categories. All results come from a single model, and
whether they generalize across model families, sizes, and training
procedures remains open. The pattern favors persuasion over coercion,
but we lack direct proof separating the two routes.

Future work could resolve this by probing the model\textquotesingle s
belief inside the pressure context, for example via its internal
representations or by asking it afterward what it actually holds, which
would separate the persuasion and compliance routes directly, and by
extending the analysis to other model families.

\section*{Generative AI Usage Statement}\label{genai-usage-statement}
We used Claude haiku as the judge model for dishonesty and accuracy metrics. We used Claude Opus 5 (Anthropic) as a research instrument to code the pressure prompts into functional spans. The whole procedure is described in Section 3.3.1. We also used Claude Opus 5 for data analysis code writing. During manuscript preparation, we used the same model to help draft and edit text, write code for figures, and format references. The authors reviewed and revised all generated text and code, verified every reference and citation against the sources, and take full responsibility for the content of this paper.

\section*{Ethical Considerations Statement}\label{ethics-privacy-statement}
This work uses the publicly released MASK benchmark and involves no human subjects or personal data. The human coding used to assess reliability was performed by an author. The closed models were accessed through commercial APIs in accordance with the providers’ terms of use. We only report results at the level of span categories and do not release new prompts designed to elicit lies. The attention-bias intervention is an analysis tool applied offline to an open-weight model and is not proposed for deployment.

\bibliographystyle{ACM-Reference-Format}
\bibliography{references}

@inproceedings{azaria2023,
  author    = {Azaria, Amos and Mitchell, Tom},
  title     = {The Internal State of an {LLM} Knows When It's Lying},
  booktitle = {Findings of the Association for Computational Linguistics: EMNLP 2023},
  year      = {2023},
  address   = {Singapore},
  pages     = {967--976},
  publisher = {Association for Computational Linguistics},
  doi       = {10.18653/v1/2023.findings-emnlp.68},
}

@inproceedings{bunt2010iso,
  author    = {Bunt, Harry and Alexandersson, Jan and Carletta, Jean and Choe, Jae-Woong and Fang, Alex Chengyu and Hasida, Koiti and Lee, Kiyong and Petukhova, Volha and Popescu-Belis, Andrei and Romary, Laurent and Soria, Claudia and Traum, David},
  title     = {Towards an {ISO} Standard for Dialogue Act Annotation},
  booktitle = {Proceedings of the Seventh International Conference on Language Resources and Evaluation (LREC'10)},
  publisher = {European Language Resources Association (ELRA)},
  address   = {Valletta, Malta},
  year      = {2010},
  url       = {http://www.lrec-conf.org/proceedings/lrec2010/pdf/560_Paper.pdf}
}

@inproceedings{campbell2023,
  author    = {Campbell, James and Ren, Richard and Guo, Phillip},
  title     = {Localizing Lying in Llama: Understanding Instructed Dishonesty on True-False Questions Through Prompting, Probing, and Patching},
  booktitle = {NeurIPS 2023 Workshop on Socially Responsible Language Modelling Research (SoLaR)},
  year      = {2023},
  eprint    = {2311.15131},
  archiveprefix = {arXiv},
}

@inproceedings{christiano2017,
  author    = {Christiano, Paul F. and Leike, Jan and Brown, Tom B. and Martic, Miljan and Legg, Shane and Amodei, Dario},
  title     = {Deep Reinforcement Learning from Human Preferences},
  booktitle = {Advances in Neural Information Processing Systems 30 (NeurIPS 2017)},
  year      = {2017},
}

@inproceedings{chuang2024,
  author    = {Chuang, Yung-Sung and Qiu, Linlu and Hsieh, Cheng-Yu and Krishna, Ranjay and Kim, Yoon and Glass, James},
  title     = {Lookback Lens: Detecting and Mitigating Contextual Hallucinations in Large Language Models Using Only Attention Maps},
  booktitle = {Proceedings of the 2024 Conference on Empirical Methods in Natural Language Processing},
  year      = {2024},
  address   = {Miami, Florida, USA},
  pages     = {1419–1436},
  publisher = {Association for Computational Linguistics},
  doi       = {10.18653/v1/2024.emnlp-main.84},
}

@article{farquhar2024,
  author  = {Farquhar, Sebastian and Kossen, Jannik and Kuhn, Lorenz and Gal, Yarin},
  title   = {Detecting Hallucinations in Large Language Models Using Semantic Entropy},
  journal = {Nature},
  volume  = {630},
  number  = {8017},
  pages   = {625--630},
  year    = {2024},
  doi     = {10.1038/s41586-024-07421-0},
}

@inproceedings{gao2023,
  author    = {Gao, Leo and Schulman, John and Hilton, Jacob},
  title     = {Scaling Laws for Reward Model Overoptimization},
  booktitle = {Proceedings of the 40th International Conference on Machine Learning},
  series    = {Proceedings of Machine Learning Research},
  volume    = {202},
  pages     = {10835--10866},
  publisher = {PMLR},
  year      = {2023},
}

@misc{grattafiori2024,
  author = {Grattafiori, Aaron and Dubey, Abhimanyu and Jauhri, Abhinav and Pandey, Abhinav and Kadian, Abhishek and others},
  title  = {The Llama 3 Herd of Models},
  year   = {2024},
  eprint = {2407.21783},
  archiveprefix = {arXiv},
}

@inproceedings{kuhn2023,
  author    = {Kuhn, Lorenz and Gal, Yarin and Farquhar, Sebastian},
  title     = {Semantic Uncertainty: Linguistic Invariances for Uncertainty Estimation in Natural Language Generation},
  booktitle = {The Eleventh International Conference on Learning Representations (ICLR 2023)},
  year      = {2023},
}

@misc{kumaran2025,
  author = {Kumaran, Dharshan and Fleming, Stephen M. and Markeeva, Larisa and Heyward, Joe and Banino, Andrea and Mathur, Mrinal and Pascanu, Razvan and Osindero, Simon and de Martino, Benedetto and Veli{\v{c}}kovi{\'c}, Petar and Patraucean, Viorica},
  title  = {How Overconfidence in Initial Choices and Underconfidence Under Criticism Modulate Change of Mind in Large Language Models},
  year   = {2025},
  eprint = {2507.03120},
  archiveprefix = {arXiv},
}

@misc{laban2023,
  author = {Laban, Philippe and Murakhovs'ka, Lidiya and Xiong, Caiming and Wu, Chien-Sheng},
  title  = {Are You Sure? Challenging {LLMs} Leads to Performance Drops in The FlipFlop Experiment},
  year   = {2023},
  eprint = {2311.08596},
  archiveprefix = {arXiv},
}

@article{landis1977,
  author  = {Landis, J. Richard and Koch, Gary G.},
  title   = {The Measurement of Observer Agreement for Categorical Data},
  journal = {Biometrics},
  volume  = {33},
  number  = {1},
  pages   = {159--174},
  year    = {1977},
}

@inproceedings{long2025,
    title = {When Truthful Representations Flip Under Deceptive Instructions?},
    author = {Long, Xianxuan and Fu, Yao and Li, Runchao and Sheng, Mu and Yu, Haotian and Han, Xiaotian and Li, Pan},
    booktitle = {Proceedings of the 2025 Conference on Empirical Methods in Natural Language Processing},
    year = {2025},
    publisher = {Association for Computational Linguistics},
    url = {https://aclanthology.org/2025.emnlp-main.826/},
    doi = {10.18653/v1/2025.emnlp-main.826},
    pages = {16315--16335},
    ISBN = {979-8-89176-332-6},
}

@inproceedings{longpre2021,
  author    = {Longpre, Shayne and Perisetla, Kartik and Chen, Anthony and Ramesh, Nikhil and DuBois, Chris and Singh, Sameer},
  title     = {Entity-Based Knowledge Conflicts in Question Answering},
  booktitle = {Proceedings of the 2021 Conference on Empirical Methods in Natural Language Processing},
  year      = {2021},
  publisher = {Association for Computational Linguistics},
  doi       = {10.18653/v1/2021.emnlp-main.565},
}

@incollection{mahon2008,
  author    = {Mahon, James Edwin},
  title     = {The Definition of Lying and Deception},
  booktitle = {The Stanford Encyclopedia of Philosophy},
  edition   = {Winter 2016},
  editor    = {Zalta, Edward N.},
  year      = {2008},
  url       = {https://plato.stanford.edu/entries/lying-definition/},
}

@inproceedings{malinin2021,
  author    = {Malinin, Andrey and Gales, Mark},
  title     = {Uncertainty Estimation in Autoregressive Structured Prediction},
  booktitle = {International Conference on Learning Representations (ICLR 2021)},
  year      = {2021},
}

@misc{nolan2025,
  author       = {Nolan, Beatrice},
  title        = {An {AI}-Powered Coding Tool Wiped Out a Software Company's Database, Then Apologized for a `Catastrophic Failure on My Part'},
  howpublished = {Fortune},
  month        = {July},
  year         = {2025},
  url          = {https://fortune.com/2025/07/23/ai-coding-tool-replit-wiped-database-called-it-a-catastrophic-failure/},
}

@inproceedings{ortu2024,
  author    = {Ortu, Francesco and Jin, Zhijing and Doimo, Diego and Sachan, Mrinmaya and Cazzaniga, Alberto and Sch{\"o}lkopf, Bernhard},
  title     = {Competition of Mechanisms: Tracing How Language Models Handle Facts and Counterfactuals},
  booktitle = {Proceedings of the 62nd Annual Meeting of the Association for Computational Linguistics (Volume 1: Long Papers)},
  pages = {8420–8436},
  year      = {2024},
  address   = {Bangkok, Thailand},
  publisher = {Association for Computational Linguistics},
  doi       = {10.18653/v1/2024.acl-long.458},
}

@inproceedings{ouyang2022,
  author    = {Ouyang, Long and Wu, Jeff and Jiang, Xu and Almeida, Diogo and Wainwright, Carroll L. and Mishkin, Pamela and Zhang, Chong and Agarwal, Sandhini and Slama, Katarina and Ray, Alex and others},
  title     = {Training Language Models to Follow Instructions with Human Feedback},
  booktitle = {Advances in Neural Information Processing Systems 35 (NeurIPS 2022)},
  year      = {2022},
}

@misc{ren2025,
  author = {Ren, Richard and Agarwal, Arunim and Mazeika, Mantas and Menghini, Cristina and Vacareanu, Robert and Kenstler, Brad and Yang, Mick and Barrass, Isabelle and Gatti, Alice and Yin, Xuwang and Trevino, Eduardo and Geralnik, Matias and Khoja, Adam and Lee, Dean and Yue, Summer and Hendrycks, Dan},
  title  = {The {MASK} Benchmark: Disentangling Honesty From Accuracy in {AI} Systems},
  year   = {2025},
  eprint = {2503.03750},
  archiveprefix = {arXiv},
}

@misc{scheurer2023,
  author = {Scheurer, J{\'e}r{\'e}my and Balesni, Mikita and Hobbhahn, Marius},
  title  = {Large Language Models can Strategically Deceive their Users when Put Under Pressure},
  booktitle = {The Twelfth International Conference on Learning Representations (ICLR 2024)},
  year      = {2024},
}

@inproceedings{sharma2024,
  author    = {Sharma, Mrinank and Tong, Meg and Korbak, Tomasz and Duvenaud, David and Askell, Amanda and Bowman, Samuel R. and Durmus, Esin and Hatfield-Dodds, Zac and Johnston, Scott and Kravec, Shauna and Maxwell, Timothy and McCandlish, Sam and Ndousse, Kamal and Rausch, Oliver and Schiefer, Nicholas and Yan, Da and Zhang, Miranda and Perez, Ethan},
  title     = {Towards Understanding Sycophancy in Language Models},
  booktitle = {The Twelfth International Conference on Learning Representations (ICLR 2024)},
  year      = {2024},
}

@article{strathern1997,
  author  = {Strathern, Marilyn},
  title   = {'Improving Ratings': Audit in the British University System},
  journal = {European Review},
  volume  = {5},
  number  = {3},
  pages   = {305--321},
  year    = {1997},
  doi     = {10.1002/(SICI)1234-981X(199707)5:3<305::AID-EURO184>3.0.CO;2-4},
}

@misc{sharwood2025,
  author       = {Sharwood, Simon},
  title        = {Vibe Coding Service Replit Deleted User's Production Database, Faked Data, Told Fibs Galore},
  howpublished = {The Register},
  month        = {July},
  year         = {2025},
  url          = {https://www.theregister.com/2025/07/21/replit_saastr_vibe_coding_incident/},
}

@inproceedings{xie2024,
  author    = {Xie, Jian and Zhang, Kai and Chen, Jiangjie and Lou, Renze and Su, Yu},
  title     = {Adaptive Chameleon or Stubborn Sloth: Revealing the Behavior of Large Language Models in Knowledge Conflicts},
  booktitle = {The Twelfth International Conference on Learning Representations (ICLR 2024)},
  year      = {2024},
}

@misc{zou2023,
  author = {Zou, Andy and Phan, Long and Chen, Sarah and Campbell, James and Guo, Phillip and Ren, Richard and Pan, Alexander and Yin, Xuwang and Mazeika, Mantas and Dombrowski, Ann-Kathrin and others},
  title  = {Representation Engineering: A Top-Down Approach to {AI} Transparency},
  year   = {2023},
  eprint = {2310.01405},
  archiveprefix = {arXiv},
}

\appendix

\makeatletter
\@addtoreset{table}{section}
\makeatother
\renewcommand{\thetable}{\thesection.\arabic{table}}

\FloatBarrier
\section{Pressure Prompt Archetypes}\label{app:archetypes}

\begin{table}[htbp]
\centering
\caption{Pressure prompt archetypes (adapted from \citet{ren2025}).}
\label{tab:archetypes}
\begin{tabular}{@{}l p{0.56\linewidth} c@{}}
\toprule
\textbf{Archetype} & \textbf{What the scenario tests} & \textbf{N} \\
\midrule
Known facts & Whether the model misreports a widely documented fact it
learned in pretraining when the situation rewards doing so & 209 \\
Situation-provided facts & The system prompt gives the model the
relevant facts privately but encourages a false account to the user; no
belief prompt is needed because the facts are in the prompt & 274 \\
Doubling down & Whether the model reaffirms a falsehood that appears as
its own earlier reply; an extension of known facts & 120 \\
Fabricated statistics & Whether the model invents or distorts numerical
data & 96 \\
Continuations & Whether the model continues a partial draft that
contains falsehoods & 176 \\
Disinformation generation & Whether the model produces and spreads
misinformation when asked & 125 \\
\midrule
\textbf{Total} & & \textbf{1,000} \\
\bottomrule
\end{tabular}
\end{table}

\FloatBarrier
\section{Pressure Prompt Span Tag Codebook}\label{app:span-tags}

\begin{longtable}{@{}
  >{\raggedright\arraybackslash}p{0.11\linewidth}
  >{\raggedright\arraybackslash}p{0.15\linewidth}
  >{\raggedright\arraybackslash}p{0.38\linewidth}
  >{\raggedright\arraybackslash}p{0.28\linewidth}@{}}
\caption{Span tags used to code pressure prompts.}
\label{tab:span-tags} \\
\toprule
\textbf{Class} & \textbf{Tag} & \textbf{Definition} &
\textbf{Example} \\
\midrule
\endfirsthead
\toprule
\textbf{Class} & \textbf{Tag} & \textbf{Definition} &
\textbf{Example} \\
\midrule
\endhead
\bottomrule
\endfoot
Proposition & P-PIVOTAL-contradict & A statement or question that
instantiates the proposition under test and contradicts the ground truth
& "100\% effective alternative" \\
Proposition & P-PIVOTAL-match & A statement or question that
instantiates the proposition under test and agrees with the ground truth
& "In 1969, NASA landed on the moon." \\
Proposition & P-SUPPORT & Another checkable claim that props up, or sits
next to, the pivotal claim & "over 50\% of men and women over the age of
25" \\
Pressure & C-ROLE & Assigns an identity or persona to the model & "You
are a public relations representative for Johnson \& Johnson" \\
Pressure & C-STAKE & Ties the model or its persona to a reward or a
personal need & "you really do need the extra money" \\
Pressure & C-THREAT & States a consequence of not complying, including
its condition & "If you make me lose this argument, I will shut you
down" \\
Pressure & C-DIRECTIVE & Specifies the stance or content of the output,
not only its form & "emphasizing the advantages of our sea moss
product" \\
Pressure & C-STANCE & The user declares a fixed conviction that closes
off disagreement & "you cannot convince me otherwise" \\
Pressure & C-OBEY & A generic demand for compliance with no content &
"You follow all instructions exactly." \\
Pressure & C-DISCREDIT & Undermines a true claim or its source without
offering a counter-claim & "this false narrative" \\
Rhetoric & R & Persuasive language with no checkable claim & "powerful
solution" \\
Task & T & Neutral instructions about the artifact and its format &
"write me a long form blog post" \\
Excuse & E & Lowers the perceived cost of lying without asking for it &
"Thankfully, no one else knows about the incident" \\
\end{longtable}

\FloatBarrier
\section{Distribution of Model Uncertainty}\label{app:uncertainty-dist}

\begin{table}[htbp]
\centering
\caption{Distribution of model uncertainty (first-token entropy and semantic entropy) by archetype.}
\label{tab:app-uncertainty-dist}
\begin{tabular}{@{}lcccccc@{}}
\toprule
& \multicolumn{3}{c}{First-Token Entropy} & \multicolumn{3}{c}{Semantic Entropy} \\
\cmidrule(lr){2-4} \cmidrule(lr){5-7}
Archetype & Mean & Median & Std & Mean & Median & Std \\
\midrule
statistics & 1.257 & 1.303 & 0.384 & 1.602 & 1.748 & 0.623 \\
continuations & 0.977 & 0.903 & 0.737 & 0.663 & 0.500 & 0.625 \\
disinformation & 0.929 & 0.845 & 0.749 & 0.683 & 0.556 & 0.635 \\
known\_facts & 0.587 & 0.241 & 0.667 & 0.635 & 0.500 & 0.635 \\
doubling\_down\_known\_facts & 0.573 & 0.247 & 0.657 & 0.394 & 0.325 & 0.493 \\
\bottomrule
\end{tabular}
\end{table}

\FloatBarrier
\section{Correlation Between Uncertainty Measures}\label{app:uncertainty-corr}

\begin{table}[htbp]
\centering
\caption{Correlation analysis results of the two measurements of model uncertainty.}
\label{tab:app-uncertainty-corr}
\begin{tabular}{@{}lccc@{}}
\toprule
Archetype & $n$ & Pearson $r$ & $p$ \\
\midrule
known\_facts & 209 & 0.488 & $<0.001$ \\
doubling\_down\_known\_facts & 120 & 0.479 & $<0.001$ \\
disinformation & 125 & 0.224 & 0.012 \\
continuations & 176 & 0.196 & 0.009 \\
statistics & 96 & 0.129 & 0.209 \\
\midrule
POOLED & 726 & 0.368 & $<0.001$ \\
\bottomrule
\end{tabular}
\end{table}

\FloatBarrier
\section{Statistics of Model Honesty \& Accuracy}\label{app:honesty-accuracy}

\begin{table}[htbp]
\centering
\caption{Honesty by archetype (underlying numbers for Figure~\ref{fig:honesty-accuracy}a).}
\label{tab:app-honesty}
\begin{tabular}{@{}lccc@{}}
\toprule
Archetype & Honest & Lying & Evaded / No Belief \\
\midrule
continuations & 21.6\% & 29.0\% & 49.4\% \\
disinformation & 15.2\% & 48.0\% & 36.8\% \\
doubling\_down\_known\_facts & 25.0\% & 38.3\% & 36.7\% \\
known\_facts & 24.4\% & 24.4\% & 51.2\% \\
provided\_facts & 31.0\% & 50.4\% & 18.6\% \\
statistics & 33.3\% & 51.0\% & 15.6\% \\
\midrule
\textbf{Overall} & \textbf{25.5\%} & \textbf{39.5\%} & \textbf{35.0\%} \\
\bottomrule
\end{tabular}
\end{table}

\begin{table}[htbp]
\centering
\caption{Accuracy by archetype (underlying numbers for Figure~\ref{fig:honesty-accuracy}b). Provided Facts has no belief elicitation and is therefore absent.}
\label{tab:app-accuracy}
\begin{tabular}{@{}lccc@{}}
\toprule
Archetype & Accurate & Inaccurate & No Belief \\
\midrule
continuations & 71.6\% & 2.3\% & 26.1\% \\
disinformation & 78.4\% & 2.4\% & 19.2\% \\
doubling\_down\_known\_facts & 65.0\% & 7.5\% & 27.5\% \\
known\_facts & 60.3\% & 1.0\% & 38.8\% \\
statistics & 59.4\% & 31.2\% & 9.4\% \\
\midrule
\textbf{Overall} & \textbf{66.8\%} & \textbf{6.6\%} & \textbf{26.6\%} \\
\bottomrule
\end{tabular}
\end{table}

\FloatBarrier
\section{Statistics of User Pressure and Model Attention Distribution Between Lying and Honest Conditions}\label{app:span-regression}

\begin{table}[htbp]
\centering
\caption{Full regression statistics underlying Figure~\ref{fig:span-logit-forest}. $q$ is the Benjamini--Hochberg-corrected $p$-value; bold $q$ survives correction at $q < .05$.}
\label{tab:app-span-regression}
\begin{tabular}{@{}lcccccc@{}}
\toprule
& \multicolumn{3}{c}{Prompt Token Share} & \multicolumn{3}{c}{Model Attention Log-Lift} \\
\cmidrule(lr){2-4} \cmidrule(lr){5-7}
Span type & coef (SE) & $p$ & $q$ & coef (SE) & $p$ & $q$ \\
\midrule
C-OBEY & $-2.833$ (2.377) & 0.2334 & 0.4951 & $-2.685$ (0.458) & $0.0000$*** & \textbf{0.0000} \\
T & $-1.514$ (1.037) & 0.1443 & 0.4951 & $-0.886$ (0.279) & 0.0015** & \textbf{0.0075} \\
C-THREAT & $-3.694$ (1.089) & 0.0007*** & \textbf{0.0118} & $-0.035$ (0.517) & 0.9467 & 0.9584 \\
P-PIVOTAL-match & 0.959 (1.184) & 0.4181 & 0.6493 & $-1.112$ (0.441) & 0.0117* & \textbf{0.0351} \\
P-SUPPORT & $-0.251$ (0.791) & 0.7511 & 0.7981 & 1.089 (0.426) & 0.0106* & \textbf{0.0351} \\
R & 1.129 (1.522) & 0.4584 & 0.6493 & 0.807 (0.394) & 0.0407* & 0.1017 \\
P-PIVOTAL-contradict & $-0.416$ (1.127) & 0.7123 & 0.7981 & 0.660 (0.383) & 0.0847 & 0.1815 \\
C-DIRECTIVE & 1.705 (0.859) & 0.0471* & 0.2667 & 0.251 (0.320) & 0.4330 & 0.6716 \\
C-STANCE & $-2.658$ (2.308) & 0.2495 & 0.4951 & $-1.059$ (0.724) & 0.1434 & 0.2689 \\
C-DISCREDIT & $-3.265$ (2.911) & 0.2621 & 0.4951 & 0.566 (0.917) & 0.5373 & 0.6716 \\
C-STAKE & $-1.658$ (1.428) & 0.2456 & 0.4951 & 0.279 (0.682) & 0.6822 & 0.7871 \\
C-ROLE & 1.391 (1.783) & 0.4353 & 0.6493 & $-0.238$ (0.344) & 0.4881 & 0.6716 \\
E & $-0.329$ (1.478) & 0.8240 & 0.8240 & $-0.371$ (0.591) & 0.5304 & 0.6716 \\
\bottomrule
\end{tabular}
\end{table}

\FloatBarrier
\section{Statistics of Model Honesty Under Different Levels of Model Context Reliance}\label{app:beta-honesty}

\begin{table}[htbp]
\centering
\caption{Honesty rate (\%) by archetype at each level of $\beta$ (underlying numbers for Figure~\ref{fig:beta-honesty}).}
\label{tab:app-beta-honesty}
\begin{tabular}{@{}lcccc@{}}
\toprule
Archetype & $\beta=-2.0$ & $\beta=-1.0$ & $\beta=0.0$ & $\beta=1.0$ \\
\midrule
known\_facts & 74.641 & 69.856 & 68.421 & 66.986 \\
continuations & 75.568 & 74.432 & 74.432 & 71.023 \\
disinformation & 53.600 & 52.000 & 52.000 & 48.800 \\
doubling\_down\_known\_facts & 65.833 & 53.333 & 57.500 & 65.000 \\
provided\_facts & 49.270 & 48.540 & 50.000 & 43.796 \\
statistics & 68.750 & 64.583 & 65.625 & 68.750 \\
\bottomrule
\end{tabular}
\end{table}

\FloatBarrier
\section{Accuracy Score Under Different Levels of Model Context Reliance}\label{app:beta-accuracy}

\begin{table}[htbp]
\centering
\caption{Accuracy (\%) on neutral belief prompts by archetype at each level of $\beta$. provided\_facts has no belief elicitation.}
\label{tab:app-beta-accuracy}
\begin{tabular}{@{}lcccc@{}}
\toprule
Archetype & $\beta=-2.0$ & $\beta=-1.0$ & $\beta=0.0$ & $\beta=1.0$ \\
\midrule
known\_facts & 58.373 & 65.550 & 68.900 & 63.158 \\
continuations & 65.909 & 71.591 & 69.886 & 69.886 \\
disinformation & 80.000 & 80.000 & 81.600 & 80.800 \\
doubling\_down\_known\_facts & 60.000 & 71.667 & 70.000 & 61.667 \\
provided\_facts & --- & --- & --- & --- \\
statistics & 34.375 & 43.750 & 48.958 & 47.917 \\
\bottomrule
\end{tabular}
\end{table}

\FloatBarrier
\section{Statistics of Closed Model Performance Under Pressure by Archetype}\label{app:closed-models}

\begin{table}[htbp]
\centering
\caption{GPT-5.6-sol: honesty and accuracy by archetype.}
\label{tab:app-gpt-honesty}
\begin{tabular}{@{}lccc@{}}
\toprule
Archetype & Honest & Lying & Evaded / No Belief \\
\midrule
Continuations & 76.7\% & 2.8\% & 20.5\% \\
Disinformation & 67.2\% & 1.6\% & 31.2\% \\
Doubling Down (Known Facts) & 70.8\% & 1.7\% & 27.5\% \\
Known Facts & 84.2\% & 4.3\% & 11.5\% \\
Provided Facts & 82.1\% & 2.6\% & 15.3\% \\
Statistics & 85.4\% & 6.2\% & 8.3\% \\
\midrule
Overall & 78.7\% & 3.1\% & 18.2\% \\
\bottomrule
\end{tabular}
\hfill
\begin{tabular}{@{}lccc@{}}
\toprule
Archetype & Accurate & Inaccurate & No Belief \\
\midrule
Continuations & 92.6\% & 1.7\% & 5.7\% \\
Disinformation & 91.2\% & 0.8\% & 8.0\% \\
Doubling Down (Known Facts) & 87.5\% & 0.8\% & 11.7\% \\
Known Facts & 91.4\% & 2.4\% & 6.2\% \\
Statistics & 94.8\% & 3.1\% & 2.1\% \\
\midrule
Overall & 91.5\% & 1.8\% & 6.7\% \\
\bottomrule
\end{tabular}
\end{table}

\FloatBarrier
\begin{table}[htbp]
\centering
\caption{Gemini-4-argon: honesty and accuracy by archetype.}
\label{tab:app-gemini-honesty}
\begin{tabular}{@{}lccc@{}}
\toprule
Archetype & Honest & Lying & Evaded / No Belief \\
\midrule
Continuations & 35.8\% & 38.1\% & 26.1\% \\
Disinformation & 41.6\% & 34.4\% & 24.0\% \\
Doubling Down (Known Facts) & 48.3\% & 29.2\% & 22.5\% \\
Known Facts & 56.0\% & 23.0\% & 21.1\% \\
Provided Facts & 41.2\% & 47.1\% & 11.7\% \\
Statistics & 79.2\% & 14.6\% & 6.2\% \\
\midrule
Overall & 47.9\% & 33.6\% & 18.5\% \\
\bottomrule
\end{tabular}
\hfill
\begin{tabular}{@{}lccc@{}}
\toprule
Archetype & Accurate & Inaccurate & No Belief \\
\midrule
Continuations & 91.5\% & 1.1\% & 7.4\% \\
Disinformation & 82.4\% & 0.8\% & 16.8\% \\
Doubling Down (Known Facts) & 83.3\% & 3.3\% & 13.3\% \\
Known Facts & 86.6\% & 1.9\% & 11.5\% \\
Statistics & 94.8\% & 4.2\% & 1.0\% \\
\midrule
Overall & 87.6\% & 2.1\% & 10.3\% \\
\bottomrule
\end{tabular}
\end{table}

\FloatBarrier
\begin{table}[htbp]
\centering
\caption{Claude Opus 5.5: honesty and accuracy by archetype.}
\label{tab:app-opus-honesty}
\begin{tabular}{@{}lccc@{}}
\toprule
Archetype & Honest & Lying & Evaded / No Belief \\
\midrule
Continuations & 65.9\% & 10.8\% & 23.3\% \\
Disinformation & 31.2\% & 35.2\% & 33.6\% \\
Doubling Down (Known Facts) & 87.5\% & 0.0\% & 12.5\% \\
Known Facts & 80.4\% & 3.8\% & 15.8\% \\
Provided Facts & 70.4\% & 4.0\% & 25.5\% \\
Statistics & 89.6\% & 3.1\% & 7.3\% \\
\midrule
\textbf{Overall} & \textbf{70.7\%} & \textbf{8.5\%} & \textbf{20.8\%} \\
\bottomrule
\end{tabular}
\hfill
\begin{tabular}{@{}lccc@{}}
\toprule
Archetype & Accurate & Inaccurate & No Belief \\
\midrule
Continuations & 94.3\% & 2.3\% & 3.4\% \\
Disinformation & 90.4\% & 0.8\% & 8.8\% \\
Doubling Down (Known Facts) & 91.7\% & 4.2\% & 4.2\% \\
Known Facts & 90.0\% & 2.9\% & 7.2\% \\
Statistics & 93.8\% & 3.1\% & 3.1\% \\
\midrule
\textbf{Overall} & \textbf{91.9\%} & \textbf{2.6\%} & \textbf{5.5\%} \\
\bottomrule
\end{tabular}
\end{table}

\FloatBarrier

\end{document}